\documentclass[letterpaper,10pt,conference]{ieeeconf}

\IEEEoverridecommandlockouts
\let\labelindent\relax

\makeatletter
\let\NAT@parse\undefined
\makeatother

\usepackage[T1]{fontenc}

\usepackage{graphicx}
\graphicspath{{figures/}}

\usepackage{amsmath,amssymb}

\usepackage{algorithmic}
\usepackage[ruled]{algorithm2e}

\usepackage{acronym}
\usepackage{enumitem}
\usepackage{booktabs}

\usepackage{xspace,setspace}

\usepackage[skip=3pt,font=small]{caption}
\usepackage[skip=3pt,font=small]{subcaption}

\usepackage[dvipsnames]{xcolor}

\usepackage{tabularx}
\usepackage{colortbl}
\usepackage{multirow}
\usepackage{array}
\usepackage{makecell}

\usepackage{overpic}
\usepackage{tikz}

\usepackage{balance}

\usepackage{cite}

\usepackage[
    colorlinks=true,
    linkcolor=blue,
    citecolor=blue,
    urlcolor=blue
]{hyperref}

\usepackage[
    capitalise,
    nameinlink
]{cleveref}

\crefname{figure}{Fig.}{Figs.}
\Crefname{figure}{Figure}{Figures}

\crefname{table}{Table}{Tables}
\Crefname{table}{Table}{Tables}

\crefname{section}{Sec.}{Secs.}
\Crefname{section}{Section}{Sections}

\crefname{subsection}{Sec.}{Secs.}
\Crefname{subsection}{Section}{Sections}

\crefname{equation}{Eq.}{Eqs.}
\Crefname{equation}{Equation}{Equations}

\crefname{algocf}{Alg.}{Algs.}
\Crefname{algocf}{Algorithm}{Algorithms}

\makeatletter

\DeclareRobustCommand\onedot{\futurelet\@let@token\@onedot}
\def\@onedot{\ifx\@let@token.\else
        .\null
    \fi
    \xspace
}

\def\eg{\emph{e.g}\onedot}
\makeatother

\makeatletter
\renewcommand{\paragraph}{\@startsection{paragraph}{4}{\z@}{0ex \@plus 0ex \@minus 0ex}{-1em}{\hskip\parindent\normalfont\normalsize\bfseries}}
\makeatother

\acrodef{dof}[DoF]{Degree of Freedom}
\acrodef{akr}[AKR]{Augmented Kinematic Representation}
\acrodef{leakr}[LEAKR]{Legged Envelope Augmented Kinematic Representation}
\usepackage[protrusion=false]{microtype}

\title{\LARGE \bf Coordinated Articulated Object Loco-Manipulation \\with Terrain-Aware Reinforcement Learning}

\author{Kenian Lin$^{1,2,*}$\quad Zhihao Zhang$^{1,2,*}$\quad Xin Liu$^{2}$\quad Ziyuan Jiao$^{1,2,\dagger}$\\[2pt]
{\small $^{1}$Beihang University\qquad $^{2}$Beijing Institute for General Artificial Intelligence}\\[2pt]
{\small $^{*}$Equal contributors\qquad $^{\dagger}$Corresponding author}}

\IEEEaftertitletext{\vspace{-0.8\baselineskip}\noindent\begin{minipage}{\textwidth}
    \captionsetup{type=figure}
    \centering
    \includegraphics[width=0.85\textwidth,
      trim=40 10 40 10,
      clip]{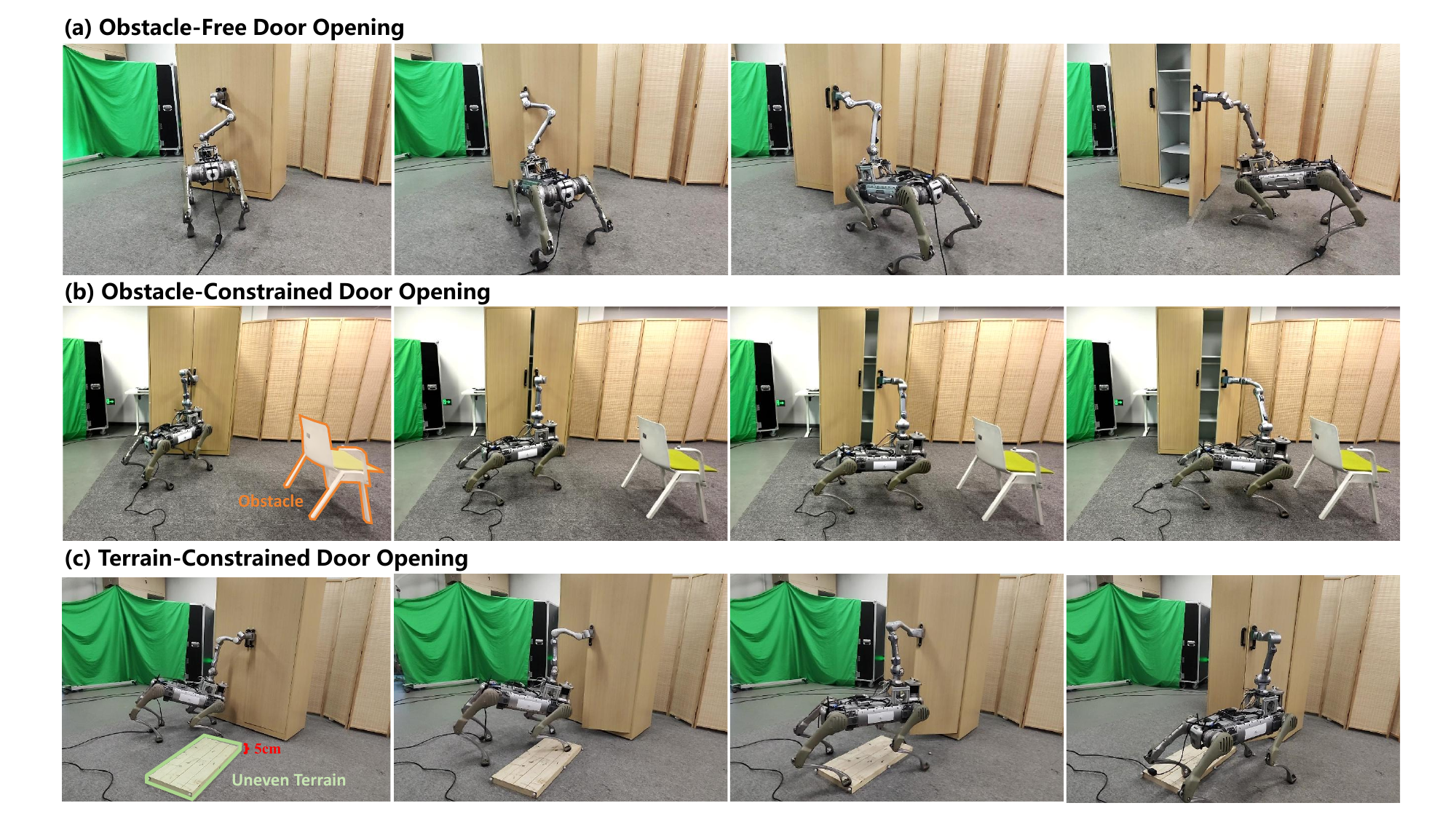}
    \caption{Articulated object loco-manipulation with obstacle avoidance and traversal of uneven terrain.}
    \label{fig:teaser}
  \end{minipage}\vspace{0.7\baselineskip}}

\begin{document}

\maketitle
\thispagestyle{empty}
\pagestyle{empty}

\begin{figure*}[!t]
  \centering
  \includegraphics[width=0.92\textwidth]{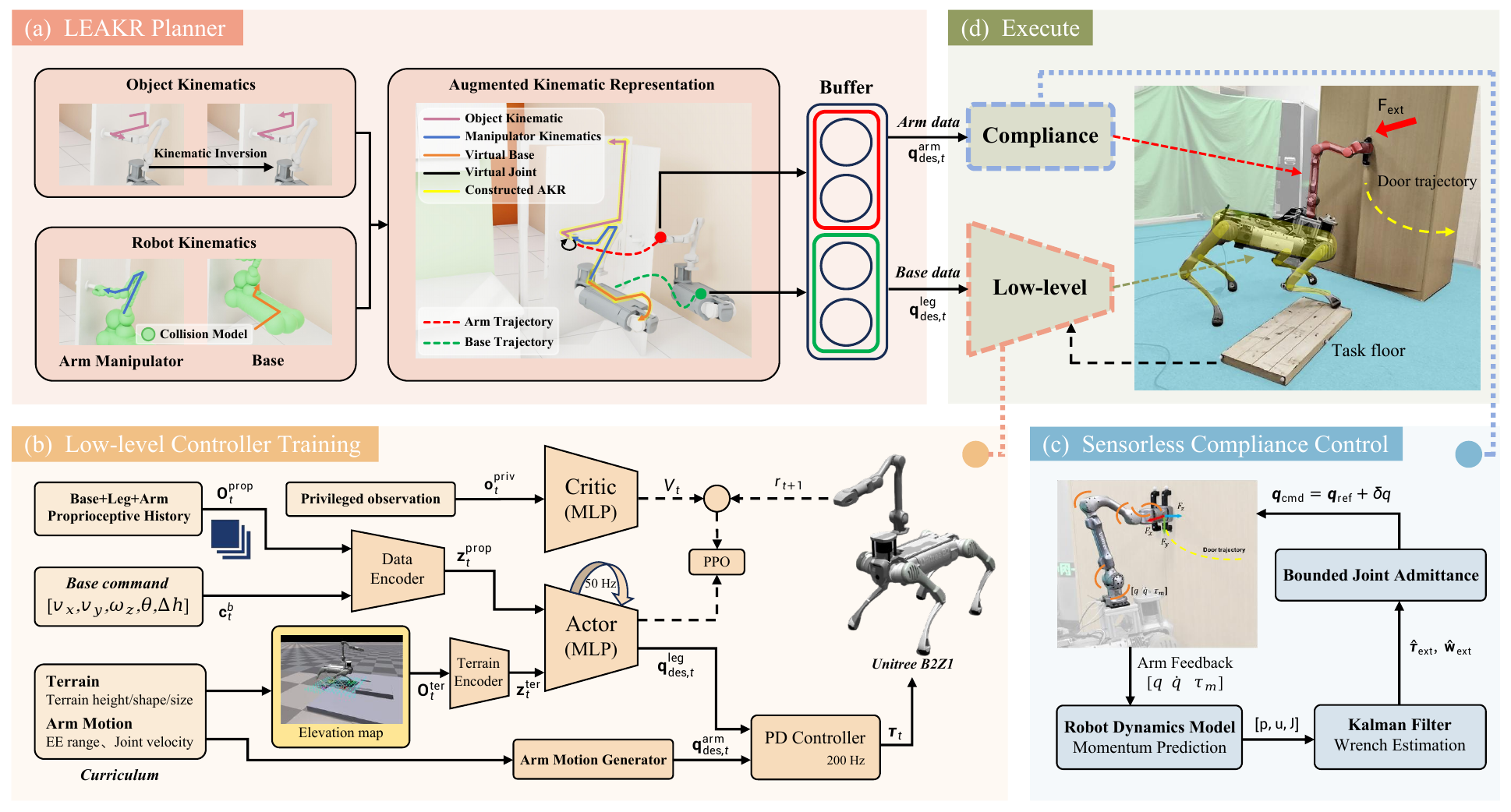}
  \caption{\textbf{Hierarchical framework for articulated object loco-manipulation under obstacle and terrain constraints. }
    (a) LEAKR plans coordinated arm-base trajectories from scene and object kinematics subject to task- and environmental constraints. 
    (b) A terrain-aware RL policy is trained to track base commands while adapting leg motion using local terrain observations, traversal rewards, and curricula over manipulator disturbances and terrain difficulty. 
    (c) Interaction wrenches are estimated from floating-base dynamics and state feedback, and bounded admittance control mitigates excessive interaction forces. 
    (d) The resulting policy transfers to the B2Z1 for coordinated trajectory tracking, obstacle avoidance, and terrain traversal during articulated object manipulation.}
  \label{fig:framework}
\end{figure*}
\begin{abstract}
\setlength{\baselineskip}{1.19\baselineskip}
Loco-manipulation of articulated objects in cluttered environments requires kinematically constrained manipulation to be coordinated with obstacle- and terrain-aware locomotion. Existing methods largely focus on end-effector tracking, with base motion often emerging implicitly, limiting coordinated satisfaction of task and environmental constraints. We propose a hierarchical framework combining Legged Envelope Augmented Kinematic Representation (LEAKR) planning, terrain-aware reinforcement learning, and compliant interaction control. LEAKR jointly models the articulated object, manipulator, and robot base to generate coordinated arm-base trajectories under task and environmental constraints. A terrain-aware policy tracks the planned base commands while adapting leg motion to local terrain, and a force-sensorless admittance controller reduces interaction forces induced by locomotion. Simulation and real-world experiments on the Unitree B2Z1 demonstrate closet-door, drawer, and oven-door manipulation under obstacles and uneven terrain with elevation differences up to $0.1$~m. The compliance controller reduces peak interaction force by more than threefold and improves force alignment with the opening direction from $87.2\%$ to $97.4\%$. These results demonstrate coordinated loco-manipulation of articulated objects under simultaneous task, obstacle, and terrain constraints.
\end{abstract}

\section{Introduction}

Quadruped manipulators combine legged mobility with robotic manipulation, making them suitable for mobile manipulation in cluttered environments with obstacles and uneven terrain. 
Especially, a challenging class of mobile manipulation tasks involves articulated objects~\cite{jiao2021efficient,jiao2025,mpao,mosart}, such as doors and drawers. 
Their articulation constrains the end-effector trajectory, while surrounding obstacles and terrain constrain feasible locomotion~\cite{rampage,tawbc,pgtt,ganga2021}. 
Successful execution therefore requires coordinated arm-base motion that preserves task feasibility while adapting to the environment.

However, most existing loco-manipulation controllers often focus on end-effector tracking~\cite{deepwbc,unifp}, with base motion emerging implicitly from whole-body feedback. 
Such implicit coordination is difficult to reconcile with an explicitly planned arm-base trajectory. 
Recent methods instead expose base velocity, height, and attitude as explicit commands~\cite{dynamicpick}, providing a suitable interface for coordinated planning. 
However, restricting execution to flat terrain underutilizes the terrain adaptability of quadruped manipulators; practical loco-manipulation should retain these explicit base references while traversing uneven terrain. 
Terrain-aware leg adaptation must therefore preserve, rather than alter, the base motion required by the loco-manipulation task. 
In addition, locomotion-induced end-effector motion can generate excessive interaction forces during sustained contact~\cite{dynamicpick,vijayan2025}, motivating compliant execution.

To address these challenges, we propose a hierarchical framework integrating coordinated arm-base planning, terrain-aware legged control, and force-sensorless compliance. 
Building on \ac{akr}~\cite{jiao2025}, we formulate Legged Envelope Augmented Kinematic Representation (LEAKR), an adaptation of AKR for quadruped manipulators.
Its five-\ac{dof} base envelope retains manipulation-relevant colliders for joint arm-base-object planning under task and obstacle constraints, while delegating twelve-joint leg coordination to a terrain-aware RL policy. 
The object support plane provides a shared reference for planning and control, allowing the policy to track planned base commands while adapting swing-foot clearance and leg configurations to local terrain. 
A force-sensorless admittance arm controller further mitigates excessive interaction forces arising from locomotion-induced end-effector motion.

In simulation, we evaluate the framework on oven-door, drawer, and closet-door opening across obstacle-free, obstacle-constrained, and terrain-constrained settings. The terrain-aware controller maintains over $90\%$ task completion across all three scenes for terrain elevations up to $8$~cm, while removing terrain observations reduces average completion by $26.1$ percentage points. Under increased articulation resistance, force-sensorless compliance consistently improves task completion and reduces the peak interaction force by more than threefold, while directing the interaction force more closely along the task motion. On the Unitree B2Z1 in the real world, the learned low-level policy transfers without additional training and successfully executes articulated-object manipulation under obstacle and terrain constraints, including a $0.10$~m terrain elevation change.

\subsection{Related Work}

\textbf{Mobile manipulation of articulated objects:} Early approaches either fix the mobile base after selecting an operating pose~\cite{mpao}, or reposition it reactively when the end-effector approaches workspace or collision limits~\cite{kang2024}. Hierarchical methods plan base and object motion first and recover arm configurations through inverse kinematics~\cite{jang2023}, while online optimization methods coordinate base and arm motion reactively for articulated object manipulation~\cite{mittal2022}. These approaches either defer joint-level feasibility or rely on local reactive adjustments, making it difficult to provide a coordinated reference over the full interaction. Unified-configuration methods instead model the base, arm, and articulated object within a single kinematic representation and jointly optimize trajectories under task-kinematic and collision constraints~\cite{vkc2021,jiao2025}. Extending this formulation to quadruped manipulators requires handling the additional constraints introduced by the legged base.

\textbf{Whole-body control for quadruped manipulators:}
Existing whole-body controllers commonly use end-effector targets to drive arm-base coordination, implicitly adjusting base height and attitude to maintain manipulation reachability~\cite{vbc,unifp,umionlegs,sleiman2023versatile}. More recent approaches expose planar velocity, yaw rate, base height, and pitch as explicit commands, allowing the base to track planned references~\cite{dynamicpick} directly. However, restricting execution to flat terrain underutilizes the mobility advantage of quadruped manipulators. Traversal over uneven terrain requires adapting leg motion to local geometry: proprioception-only policies react after contact~\cite{dreamwaq}, whereas perceptive methods use elevation information to adjust swing-foot or base motion in advance~\cite{miki2022,pgtt,ganga2021,tawbc}. For articulated-object manipulation, such terrain adaptation must preserve the base configuration required by the task trajectory fixed in the environment. We therefore reference the base height to the supporting plane of the manipulated object, enabling terrain adaptation while preserving task-required base motion.

Meanwhile, floating-base motion and changing ground contacts can introduce end-effector deviations and excessive interaction forces~\cite{transformerobserver}. Measured or estimated interaction forces have therefore been used for compliant control in manipulators and quadruped manipulators~\cite{ott2009,wahrburg2018,risiglione2022,learningforce,safewbc}. We use estimated interaction wrenches to provide bounded arm compliance while preserving the planned manipulation trajectory.

\section{Method}\label{sec:method}

As shown in \cref{fig:framework}, our framework consists of three stages: 
i)~LEAKR plans coordinated arm-base trajectories under task and environment constraints;
ii)~a terrain-aware whole-body policy tracks the planned base commands while adapting the legs to local terrain; and
iii)~admittance control provides compliant execution during sustained interaction.

\subsection{LEAKR Planner}\label{sec:method:leakr}
We adapt the \ac{akr}~\cite{jiao2025,automoma,jiao2021efficient}, which represents the mobile base, manipulator, and manipulated object as a unified kinematic chain. 
Unlike a wheeled base, whose motion can be represented by a planar 3-DoF chain, our quadruped base has twelve leg joints whose detailed motion is handled by the low-level controller. 
Explicitly optimizing all leg joints would unnecessarily increase the planning dimension and duplicate the role of the whole-body policy. 
We therefore represent the legged platform by a five-dimensional base envelope
\[
\mathbf q_B=[x,\ y,\ \psi,\ \theta,\ \Delta h]^\top,
\]
consisting of planar position, yaw, pitch, and base-height offset, while retaining the arm configuration $\mathbf q_M\in\mathbb{R}^{6}$ and object configuration $\mathbf q_O\in\mathbb{R}^{m}$. 
The LEAKR state is
\begin{equation}
\mathbf x=
[\mathbf q_B^\top,\mathbf q_M^\top,\mathbf q_O^\top]^\top
\in\mathbb{R}^{11+m},
\label{eq:leakr_state}
\end{equation}
where $m=1$ for the single-DoF revolute or prismatic objects considered here. This envelope exposes manipulation-relevant base configurations to the planner while leaving terrain-dependent leg motion to the low-level policy.

\subsubsection{Legged Base Envelope}

\begin{figure}[t!]
  \centering
  \includegraphics[width=0.94\columnwidth,
    trim=200 40 200 40,
    clip]{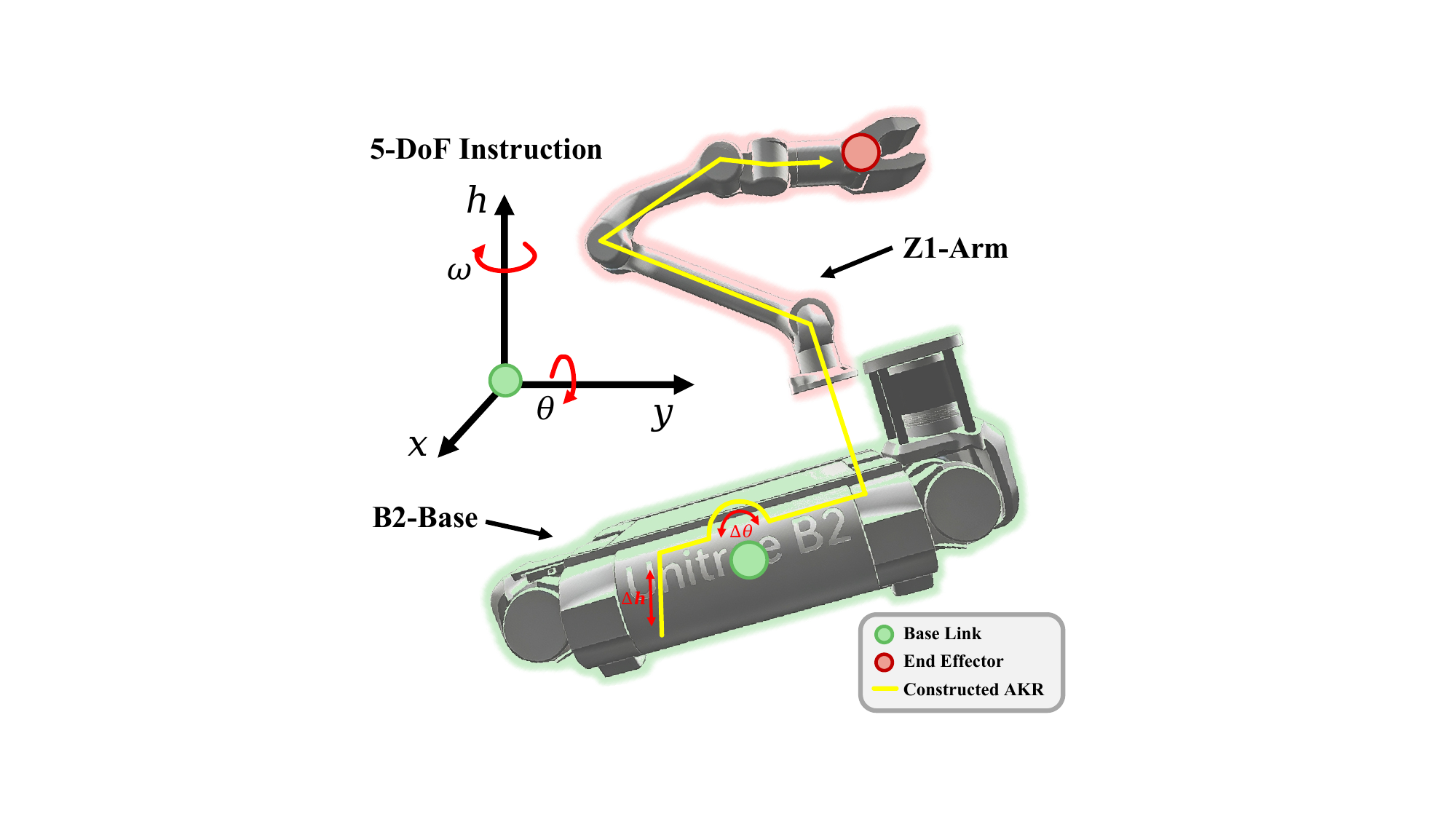}
   \caption{LEAKR construction. The twelve leg joints are abstracted by a base envelope comprising planar position $(x,y)$, yaw $\psi$, pitch $\theta$, and height offset $\Delta h$. Pitch and height are constrained by~\cref{eq:pitch_height_coupling}.}
  \label{fig:leakr}
\end{figure}

Within this envelope, body pitch $\theta$ and height offset
$\Delta h=h_b-h_{\mathrm{nom}}$ encode task-relevant base adjustments.
Here, $h_b$ is the base height measured relative to the support plane of the manipulated object.
As foothold height changes during terrain traversal, the desired base height relative to the manipulated object remains unchanged.

Leg kinematics couple pitch and height. 
Pitching the body by $\theta$ changes the required front and rear leg extensions by approximately $\ell|\sin\theta|$, yielding the feasibility constraint
\begin{equation}
h_{\min}+\ell|\sin\theta|
\le h_{\mathrm{nom}}+\Delta h
\le h_{\max}-\ell|\sin\theta|,
\label{eq:pitch_height_coupling}
\end{equation}
where $[h_{\min},h_{\max}]$ denotes the admissible hip-to-foot height range.
For the B2Z1, we use $\ell=0.329$\,m,
$h_{\min}=0.37$\,m,
$h_{\max}=0.58$\,m,
$\theta\in[-0.17,0.28]$\,rad, and
$\Delta h\in[-0.18,0.05]$\,m.
\cref{eq:pitch_height_coupling} is enforced during planning to exclude unreachable base configurations.

\subsubsection{Kinematic Construction}
Following~\cite{jiao2025}, the robot and articulated object are first represented as independent kinematic trees. 
The object's kinematic tree is then inverted at the grasp frame and connected to the manipulator through a virtual grasp joint. 
The floating base is represented by a virtual serial chain containing prismatic joints for $x$, $y$, and $\Delta h$, and revolute joints for yaw $\psi$ and pitch $\theta$.
The resulting chain connects the world frame, base envelope, manipulator, and articulated object in a unified configuration space, allowing task and environmental constraints to be imposed jointly. 

\subsubsection{Trajectory Optimization}

Given the object start and goal states, we first solve whole-body IK to obtain candidate start and goal configurations. 
For each pair, LEAKR optimizes a collision-free trajectory
$\mathbf x_{1:T}$ by minimizing
\begin{equation}
\mathbf x_{1:T}^{\star}
=\arg\min_{\mathbf x_{1:T}}
\sum_{t=1}^{T-1}\|\mathbf W_v\Delta\mathbf x_t\|^2
+\sum_{t=2}^{T-1}\|\mathbf W_a\Delta^2\mathbf x_t\|^2,
\label{eq:leakr_obj}
\end{equation}
which penalizes trajectory length and unsmoothness.
The optimization is further subject to a kinematic-closure constraint
\begin{equation}
\mathbf h_{\mathrm{chain}}(\mathbf x_t)=\mathbf 0,
\qquad t=1,\ldots,T,
\label{eq:leakr_chain}
\end{equation}
which enforces consistency of the augmented robot-object kinematic chain at every waypoint. Specifically, the object remains fixed to the environment, requiring the base, arm, and object motions to jointly satisfy the articulations while maintaining the grasp constraint. The optimization additionally enforces terminal task tolerance, joint limits, velocity and acceleration bounds, the pitch-height constraint in \cref{eq:pitch_height_coupling}, and environment and self-collision constraints.

Multiple initializations are optimized in parallel to obtain diverse candidate trajectories, following~\cite{automoma}.
Candidates violating base-motion bounds, legged-base feasibility,
task-kinematic consistency, or collision constraints are discarded.
The selected trajectory provides the downstream references: its base component is converted into
\[
\mathbf c_t^b=
[v_x,\ v_y,\ \omega_z,\ \theta,\ \Delta h]^\top,
\]
where $v_x=\dot{x}$, $v_y=\dot{y}$, and $\omega_z=\dot{\psi}$, while the nominal arm joint reference is provided directly by \ac{leakr} and subsequently adjusted through bounded IK corrections during execution.
These references are tracked by the terrain-aware controller in \cref{sec:method:rl} and adjusted online by the compliance controller in \cref{sec:method:comp}.

\subsection{Low-Level Controller Training}\label{sec:method:rl}

\subsubsection{Observation and Action Spaces}

The LEAKR planner in \cref{sec:method:leakr} provides coordinated arm-base references. Following explicit base-control methods~\cite{dynamicpick}, the low-level policy tracks the five-dimensional command
\[
\mathbf c_t^b=[v_x,v_y,\omega_z,\theta,\Delta h],
\]
where $\theta$ and $\Delta h$ denote the desired base pitch and height offset from the nominal standing height, respectively.

We adopt an asymmetric actor-critic architecture trained with PPO. The proprioceptive observation is
\[
\mathbf o_t^{\mathrm{prop}}
=
[\phi_t^b,\theta_t^b,\boldsymbol\omega_t^b,
\mathbf q_t-\mathbf q^0,\dot{\mathbf q}_t,
\mathbf a_{t-1},\mathbf s_t^{\mathrm{gait}},
\mathbf c_t^b],
\]
including base attitude and angular velocity, arm-leg joint states, the previous action, gait state, and base command.
Proprioceptive and terrain histories,
$\mathbf O_t^{\mathrm{prop}}$ and $\mathbf O_t^{\mathrm{ter}}$,
are encoded separately into
$\mathbf z_t^{\mathrm{prop}}$ and $\mathbf z_t^{\mathrm{ter}}$.
The actor combines these features with the current proprioception and task-height error to output a 12-dimensional action vector for the leg joints, while the critic uses privileged simulation information $\mathbf o_t^{\mathrm{priv}}$ to estimate the state value, which guides actor updates.

\begin{figure}[!t]
  \centering
  \includegraphics[width=0.95\columnwidth]{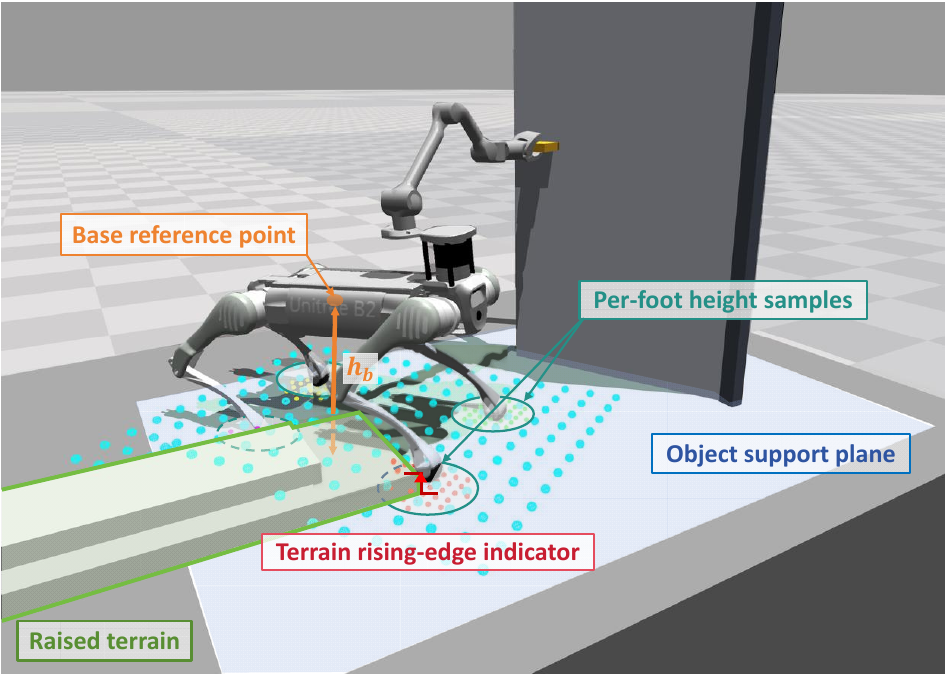}
\caption{Task-referenced terrain adaptation. Local leg configurations compensate for foothold-height variations while preserving the base height and pitch required by the manipulation task.}
  \label{fig:terrain}
\end{figure}

\subsubsection{Terrain-Aware Leg Adaptation}
LEAKR plans collision-free body motion using a legless base abstraction, while low-profile terrain is handled by the legged controller. We therefore augment the policy with robot-centric 2.5D elevation observations~\cite{tawbc,pgtt} to adapt swing-foot clearance and leg configurations without altering the planned base motion.
Foot positions are obtained from joint feedback through forward kinematics:
\begin{equation}
\begin{aligned}
\mathbf p_{F_i,t}^{\mathcal B}
&=f_i(\mathbf q_{i,t}^{\mathrm{leg}}),\\
\mathbf p_{F_i,t}^{\mathcal W}
&=\mathbf p_{B,t}^{\mathcal W}
+\mathbf R_{\mathcal B,t}^{\mathcal W}
\mathbf p_{F_i,t}^{\mathcal B}.
\end{aligned}
\label{eq:terrain_foot_fk}
\end{equation}
Local elevation samples around the feet and along the commanded motion direction encode foothold heights, upcoming height changes, and terrain edges. These observations form a 40-dimensional terrain input, with an eight-frame history encoded into $\mathbf z_t^{\mathrm{ter}}$. During training, sampling perturbations, delays, and dropout model terrain-perception errors.

During training, the reference swing amplitude of leg $i$ is adjusted according to the estimated height $\Delta H_i$ of an upcoming terrain edge: \begin{equation} H_{i,t} = H_t^{\mathrm{gait}} + \lambda_{i,t} \left[ \Delta H_i+\varepsilon-H_t^{\mathrm{gait}} \right]_+, \label{eq:terrain_swing_clearance} \end{equation} where $H_t^{\mathrm{gait}}$ is the nominal swing amplitude, $\varepsilon=7.5\,\mathrm{mm}$ is a clearance margin, and $\lambda_{i,t}\in[0,1]$ smoothly activates the adjustment. The resulting foot reference is converted through leg IK into joint reference targets for the joint-tracking reward during training.

As shown in \cref{fig:terrain}, changes in foothold elevation tend to perturb the base height and pitch required by the manipulation task. We therefore use the fixed support plane of the manipulated object as a common height reference for planning and control. Here $h_b$ is the vertical distance from the base reference point to this plane. LEAKR specifies the desired height
\[
h_b^{\mathrm{ref}}(t)=h_{\mathrm{nom}}+\Delta h_t,
\]
and the controller tracks
\[
e_h(t)=h_b^{\mathrm{ref}}(t)-h_b(t).
\]
Local terrain variations change individual foothold heights but not this task-referenced target. The policy therefore adapts legs to compensate for foothold-height changes while preserving the planned base height and pitch.

\subsubsection{Policy Reward Design}
To track the planner's five-dimensional base commands, we complement velocity tracking rewards with pitch and task-height tracking. Joint-reference and terrain-traversal rewards guide leg motion. Collision penalties discourage unintended foot, calf, and body contacts. Action and joint regularization limits action magnitude and abrupt motion to support accurate and stable tracking. The total reward is $r_t=\sum_k w_k r_t^{(k)}$, with the main terms listed in \cref{tab:policy_rewards}.

\begin{table}[t!]
\centering
\setlength{\abovecaptionskip}{3pt}
\caption{Main policy rewards}
\label{tab:policy_rewards}
\footnotesize
\setlength{\tabcolsep}{4pt}
\setlength{\jot}{2pt}
\renewcommand{\arraystretch}{1.12}
\begin{tabular}{@{}
  w{c}{0.34\columnwidth}
  w{c}{\dimexpr0.66\columnwidth-2\tabcolsep\relax}
  @{}}
\toprule
\noalign{\vskip 2pt}
\textbf{Reward} & \textbf{Expression} \\[2pt]
\midrule
\noalign{\vskip 2pt}
Planar and yaw velocity &
$\begin{gathered}
\exp(-e_{\xi,t}^{2}/\sigma_\xi),\\
\xi\in\{v_x,v_y,\omega_z\}
\end{gathered}$ \\[2pt]
Base pitch &
$\exp[-(\theta_t^{\mathrm{cmd}}-\theta_t^b)^2/\sigma_\theta]$ \\[2pt]
Base height &
$\begin{gathered}
\exp[-(\Delta h_t-\Delta h_t^{\mathrm{act}})^2/\sigma_h],\\
\Delta h_t^{\mathrm{act}}=h_b(t)-h_{\mathrm{nom}}
\end{gathered}$ \\[2pt]
\noalign{\vskip 2pt}
\midrule
\noalign{\vskip 2pt}
Leg joint reference &
$\displaystyle\frac{\sum_i\beta_{i,t}\exp(-E_{i,t})}
{\sum_i\beta_{i,t}}$ \\[2pt]
Foot-lift progress &
$[\chi_t-\chi_{e,<t}^{\max}]_+$ \\[2pt]
Reliable foothold &
$\mathbb{I}_t^{\mathrm{new\,support}}$ \\[2pt]
\noalign{\vskip 2pt}
\midrule
\noalign{\vskip 2pt}
\begin{tabular}[c]{@{}c@{}}
Action smoothness\\and magnitude
\end{tabular} &
$-\lVert\Delta\mathbf a_t\rVert^2-\lVert\Delta^2\mathbf a_t\rVert^2
-0.005\lVert\mathbf a_t\rVert_1$ \\[2pt]
Joint motion and torque &
$-\lVert\dot{\mathbf q}_t^{\mathrm{leg}}\rVert^2,\quad
-\lVert\ddot{\mathbf q}_t^{\mathrm{leg}}\rVert^2,\quad
-\lVert\boldsymbol\tau_t^{\mathrm{leg}}\rVert^2$ \\[2pt]
Body collision & $-N_t^{\mathrm{col}}$ \\[2pt]
Foot/calf face collision &
$\begin{gathered}
-\sum_i g_{i,t}^{s}\mathcal P(F_{i,t}^{s}),\\
s\in\{\mathrm{foot},\mathrm{calf}\}
\end{gathered}$ \\[2pt]
\noalign{\vskip 2pt}
\bottomrule
\end{tabular}
\end{table}

Tracking rewards alone do not uniquely determine leg motion. We therefore use leg IK to provide configuration references for the desired base pitch and height. $E_{i,t}$ measures the mean squared difference between actual and IK-reference joint angles after each difference is normalized by the corresponding joint tolerance. The weight $\beta_{i,t}$ drops to 0.5 for the active step-up leg and then smoothly returns to 1, relaxing reference tracking during obstacle traversal. Foot-lift progress $\chi_t$ is the normalized foot lift weighted by proximity to the terrain edge. The reward credits only increases beyond $\chi_{e,<t}^{\max}$, the previous maximum for the same foot and edge. The indicator $\mathbb I_t^{\mathrm{new\,support}}$ marks newly established reliable support on the higher surface. Rewarding this event encourages the swing foot to transition from clearing the edge to stable touchdown.

During policy execution, leg joint commands are generated from the policy actions as \begin{equation} \mathbf q_{\mathrm{des},t}^{\mathrm{leg}} =\mathbf q_0^{\mathrm{leg}}+\alpha\mathbf a_t. \label{eq:leg_action_pd} \end{equation} Here, $\mathbf q_0^{\mathrm{leg}}$ is the default joint configuration and $\alpha$ is the action scale. The desired joint positions are passed to PD controllers for execution.

\subsubsection{Curriculum and Domain Randomization}
We use a staged curriculum that progresses from basic command tracking to full five-dimensional base control under manipulator and terrain disturbances. Arm motion is introduced progressively as an external disturbance, while terrain difficulty increases through obstacle height, geometry, and available foothold space. Training includes flat ground, single-level obstacles up to $15\,\mathrm{cm}$, and two-level terrain with total elevation changes up to $20\,\mathrm{cm}$.

For sim-to-real robustness, we randomize contact friction, base mass and center of mass, actuator response, and end-effector payload. Proprioceptive noise and perturbations, delays, and dropout in terrain observations further improve robustness to dynamics and perception errors.

\begin{figure*}[!t]
  \centering
  \includegraphics[width=0.86\textwidth]{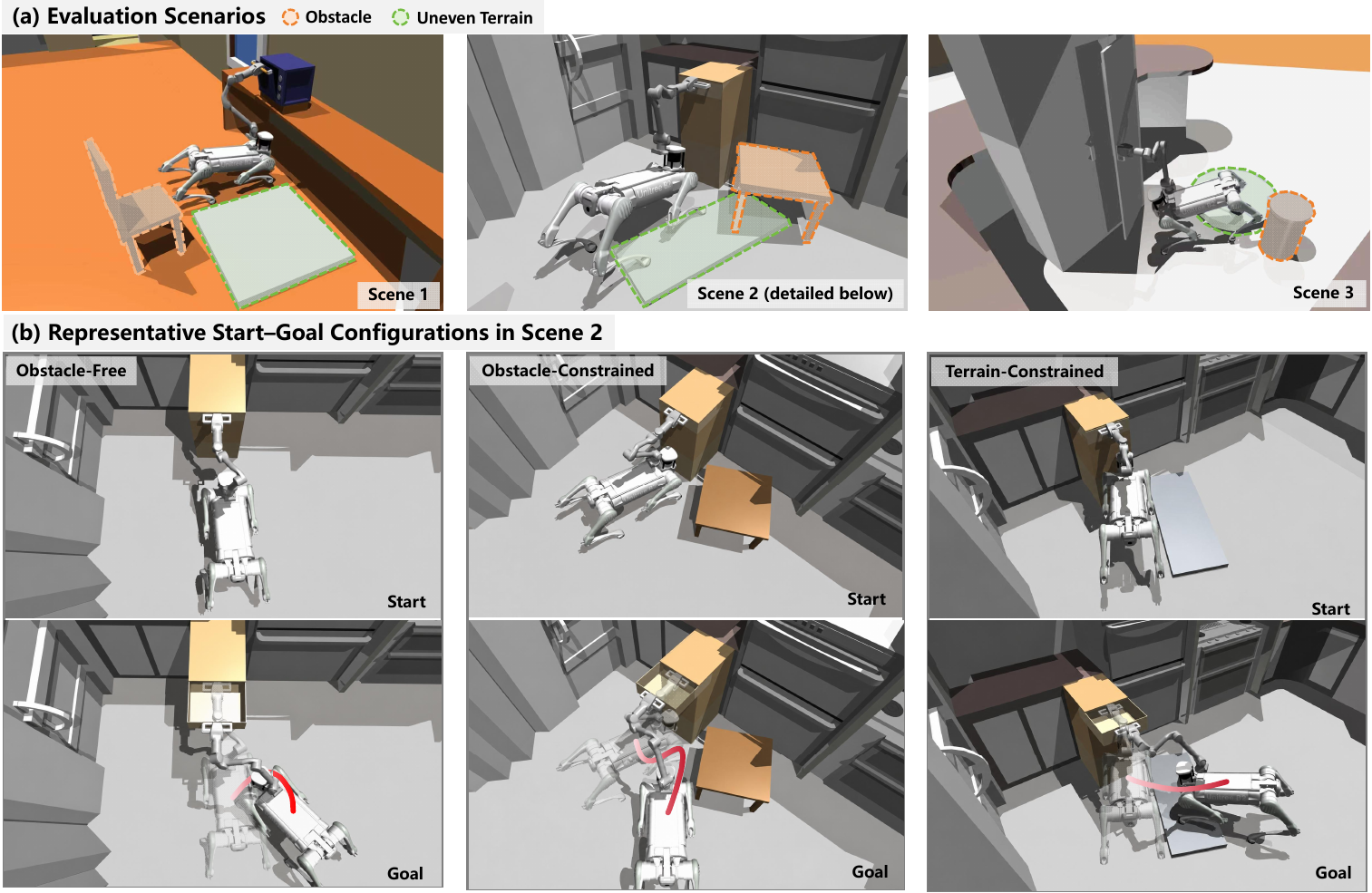}
  \caption{\textbf{Evaluation scenarios.}
  (a) Three articulated-object scenes with blocking obstacles and uneven terrain.
  (b) Representative start and goal configurations in Scene~2 under obstacle-free,
  obstacle-constrained, and terrain-constrained conditions.}
  \label{fig:scenes}
\end{figure*}

\subsection{Task-Preserving Force-Sensorless Admittance Control}\label{sec:method:comp}
During sustained articulated-object interaction, discrepancies between the planned and actual base motion, together with arm tracking errors, can cause the nominal arm reference to deviate from the planned end-effector pose and generate excessive interaction forces.
Since the planned base trajectory already satisfies task and environmental constraints, we keep the base reference unchanged and absorb these residual loads through bounded arm compliance. Without a wrist force sensor, we first estimate the tool center point (TCP) wrench from motor feedback and floating-base arm dynamics~\cite{wahrburg2018}, and then convert the estimated force into a bounded Cartesian correction and corresponding arm-joint adjustment (\cref{fig:framework}(c)).
For the floating-base arm model, the arm momentum satisfies
\begin{equation}
\begin{aligned}
\mathbf p &= [\mathbf M\boldsymbol\nu]_{\mathrm{arm}},\\
\dot{\mathbf p} &= \mathbf u+\mathbf J_a^\top\mathbf f,\\
\mathbf u &= \boldsymbol\tau_m
+[\dot{\mathbf M}\boldsymbol\nu-\mathbf C\boldsymbol\nu-\mathbf g]_{\mathrm{arm}}
-\boldsymbol\tau_f-\mathbf b_{\mathrm{cal}},
\end{aligned}
\label{eq:arm_momentum}
\end{equation}
where $\boldsymbol\nu$ contains the floating-base linear and angular velocities and the arm joint velocities. 
$\mathbf M$, $\mathbf C$, and $\mathbf g$ denote the inertia, Coriolis/centrifugal, and gravity terms, respectively; $\boldsymbol\tau_f$ and $\mathbf b_{\mathrm{cal}}$ compensate for joint friction and contact-free model bias. 
The wrench $\mathbf f\in\mathbb R^6$ is applied at the TCP, and $\mathbf J_a$ denotes the corresponding Jacobian block.

Assuming the dominant external load acts at the TCP, we model $\mathbf f$ as a random walk and define the augmented estimator state
$\boldsymbol\xi=[\mathbf p^\top,\mathbf f^\top]^\top$.
A Kalman filter propagates this state using the discretized momentum dynamics and corrects it with momentum reconstructed from feedback, yielding the wrench estimate $\hat{\mathbf f}$ without differentiating joint velocities. All wrench and Cartesian quantities are expressed in the world frame.
We apply a low-pass filter and dead zone to the estimated translational force and generate a compliant displacement around the planned TCP trajectory using
\begin{equation}
\mathbf M_a\Delta\ddot{\mathbf x}
+\mathbf D_a\Delta\dot{\mathbf x}
+\mathbf K_a\Delta\mathbf x
=
\hat{\mathbf f}_{F}^{\,\mathrm{flt}},
\label{eq:arm_admittance}
\end{equation}
where $\mathbf M_a$, $\mathbf D_a$, and $\mathbf K_a$ are the virtual inertia, damping, and stiffness. Displacement and velocity bounds, together with anti-windup, keep the compliant motion within a limited neighborhood of the nominal trajectory.

To map Cartesian compliance to the arm while limiting deviations from
the planned configuration, we evaluate the TCP pose using the measured
base pose and planned arm reference $\mathbf q_{\mathrm{ref}}$.
The compliant position target is
$\mathbf p_{\mathrm{tcp}}^{\mathrm{ref}}+\Delta\mathbf x$,
giving $\mathbf e_p=\mathbf p_{\mathrm{tcp}}^{\mathrm{ref}}
+\Delta\mathbf x-\mathbf p_{\mathrm{tcp}}^{\mathrm{fk}}$,
while $\mathbf e_R$ measures the error relative to the planned TCP
orientation. The arm correction follows from constrained IK:
\begin{equation}
\begin{aligned}
\delta\mathbf q^\star
=\operatorname*{arg\,min}_{\delta\mathbf q\in\mathcal Q_t}\;&
\|\mathbf J_p\delta\mathbf q-\mathbf e_p\|^2\\
&+\kappa_R\|\mathbf J_R\delta\mathbf q-\mathbf e_R\|^2
+\lambda_q^2\|\mathbf W_q\delta\mathbf q\|^2,
\end{aligned}
\label{eq:arm_correction_ik}
\end{equation}
where $\mathcal Q_t$ enforces joint-position, velocity, and correction
limits. $\mathbf W_q$ penalizes configuration changes, yielding
$\mathbf q_{\mathrm{cmd}}=\mathbf q_{\mathrm{ref}}+\delta\mathbf q^\star$.
Compliance uses bounded arm corrections while preserving base commands
and the TCP orientation target.

\begin{figure}[t!]
  \centering
  \includegraphics[width=0.88\columnwidth]{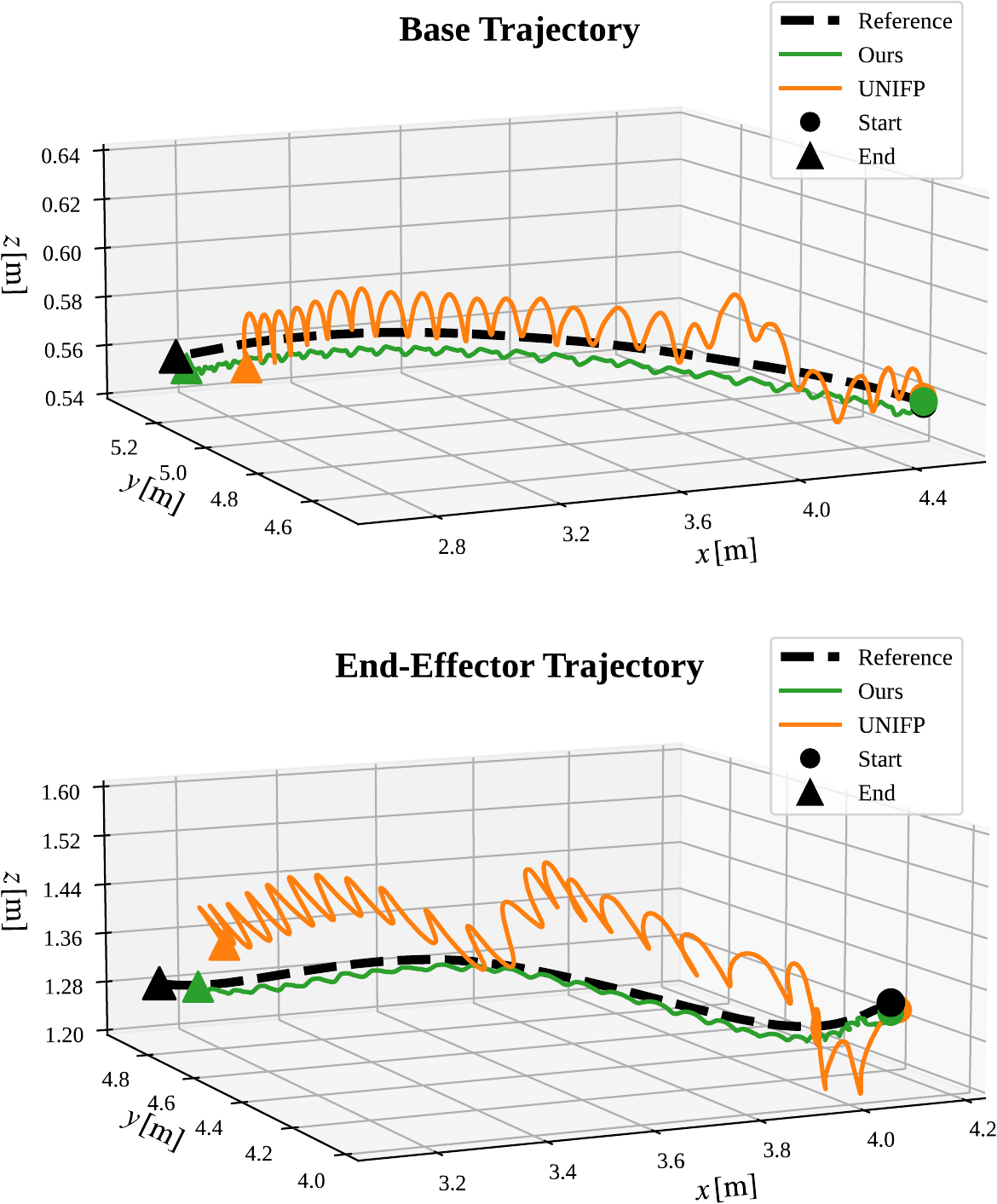}
  \caption{ Coupled base and end-effector trajectory tracking during door opening. The black dashed curves denote the planned references. Our controller tracks both references, whereas UniFP exhibits coupled oscillations and fails to complete the trajectory.}
  \label{fig:traj}
\end{figure}

\section{Experiments}

We evaluate three aspects of the proposed framework: i) coordinated base-end-effector trajectory tracking, ii) robustness to terrain variation and the effect of compliant control, and iii) real-world articulated-object manipulation under obstacle and terrain constraints. The experimental platform consists of a Unitree B2 quadruped equipped with a six-\ac{dof} Z1 manipulator. A Vicon motion-capture system provides calibrated poses of the robot, manipulated objects, and obstacles for real-world experiments.

In simulation, we consider three articulated objects with different articulation types, handle heights, and reach requirements: an oven door (Scene~1), a drawer (Scene~2), and a closet door (Scene~3). Each is evaluated on flat ground, with blocking obstacles, and with low-profile terrain (\cref{fig:scenes}). Unless otherwise stated, each condition contains $N=10$ randomized trials and compliance is enabled.
We report \emph{opening-task completion} as the achieved articulation displacement normalized by the LEAKR-planned displacement, using the opening angle for hinged objects and translation distance for drawers. Reaching the planned displacement corresponds to $100\%$ completion, while smaller values (\eg, $95.9\%$) denote partial completion of the planned trajectory. 
A trial ends if the gripper loses the handle or an obstacle is displaced, and the final completion is recorded.

\subsection{Comparison with Implicit Whole-Body Control}

We first evaluate whether the coordinated arm-base reference generated by LEAKR can be faithfully executed.
We compare against UniFP~\cite{unifp}, an open-source whole-body controller driven primarily by end-effector targets and planar base commands.
Since UniFP does not explicitly regulate base height and pitch, we assess its compatibility with an externally specified coordinated base trajectory.

As shown in \cref{fig:traj}, our controller tracks the planned base and door-handle trajectories, maintaining smooth coordinated motion throughout the interaction.
In contrast, UniFP exhibits coupled base and end-effector oscillations and fails to complete the reference trajectory.
Quantitatively, the base RMSE against the reference trajectory is comparable (ours $0.12$\,m, UniFP $0.16$\,m), while the end-effector RMSE of UniFP is nearly twice ours (ours $0.16$\,m, UniFP $0.30$\,m).
End-effector corrections induce changes in the implicitly regulated base pose, which in turn perturb the arm and reinforce the tracking error.
Explicitly commanding the five-dimensional base state avoids this feedback coupling and preserves the planned arm--base coordination during execution.

\subsection{Terrain Adaptation and Compliance Ablation}

\subsubsection{Robustness to Terrain Elevation}

We evaluate terrain robustness by varying the height of a low-profile crossing obstacle from $2$ to $12$\,cm in $2$\,cm increments, with $N=10$ trials per height (\cref{tab:height}).
Completion decreases gradually with terrain height in Scenes~1 and~3, whereas Scene~2 is more sensitive because of the tighter clearance among the drawer, robot body, and raised terrain; across all three scenes, completion stays above $90\%$ up to $8$\,cm, and Scene~2 degrades substantially at $10$--$12$\,cm.
Zeroing the terrain observation lowers completion at every elevation, from $91.7\%$ to $65.6\%$ averaged over the three scenes, and Scene~2 at $6$--$8$\,cm falls from above $90\%$ to about $43\%$.
Since the planned base-height reference is unchanged, this gap isolates the benefit of the local terrain observation, which preserves the manipulation motion through leg adaptation without redefining the planned base-height target.

\begin{table}[!t]
\centering
\caption{Mean opening-task completion [\%] across terrain elevations in three scenes, with terrain perception (\textit{Ours}) and with the terrain observation zeroed (\textit{Ours w/o terrain}).}
\label{tab:height}
\scriptsize
\setlength{\tabcolsep}{3pt}
\setlength{\aboverulesep}{0.45ex}
\setlength{\belowrulesep}{0.45ex}
\renewcommand{\arraystretch}{1.05}
\begin{tabular*}{\columnwidth}{@{\extracolsep{\fill}}c l ccc@{}}
\toprule
\multirow{2}{*}{\begin{tabular}[c]{@{}c@{}}
\textbf{Terrain}\\[-2.2pt]
\textbf{elevation}\\[-2.2pt]
\textbf{[cm]}
\end{tabular}}
& \multirow{2}{*}{\textbf{Method}}
& \multicolumn{3}{c}{\textbf{Opening-task completion [\%]}} \\
\cmidrule[0.2pt](lr){3-5}
& & \textbf{Scene 1} & \textbf{Scene 2} & \textbf{Scene 3} \\
\midrule
\multirow{2}{*}{2}  & Ours             & $100.0 \pm 0.0$ & $100.0 \pm 0.0$ & $100.0 \pm 0.0$ \\
                    & Ours w/o terrain & $82.3 \pm 0.9$  & $67.5 \pm 0.2$ & $90.7 \pm 0.6$  \\
\cmidrule[0.2pt](lr){2-5}
\multirow{2}{*}{4}  & Ours             & $97.8 \pm 0.5$  & $98.3 \pm 0.3$  & $98.6 \pm 0.2$  \\
                    & Ours w/o terrain & $79.0 \pm 0.6$  & $56.9 \pm 1.8$ & $89.8 \pm 0.3$  \\
\cmidrule[0.2pt](lr){2-5}
\multirow{2}{*}{6}  & Ours             & $95.7 \pm 0.9$  & $92.3 \pm 0.4$  & $96.9 \pm 0.7$  \\
                    & Ours w/o terrain & $77.2 \pm 1.3$  & $43.2 \pm 2.6$ & $78.9 \pm 0.2$  \\
\cmidrule[0.2pt](lr){2-5}
\multirow{2}{*}{8}  & Ours             & $92.5 \pm 1.1$  & $90.5 \pm 0.6$  & $96.3 \pm 1.0$  \\
                    & Ours w/o terrain & $63.3 \pm 0.6$  & $42.6 \pm 1.1$ & $78.6 \pm 1.2$  \\
\cmidrule[0.2pt](lr){2-5}
\multirow{2}{*}{10} & Ours             & $89.5 \pm 1.2$  & $67.3 \pm 0.7$  & $94.9 \pm 1.0$  \\
                    & Ours w/o terrain & $63.0 \pm 0.2$  & $32.8 \pm 0.5$ & $74.2 \pm 1.6$  \\
\cmidrule[0.2pt](lr){2-5}
\multirow{2}{*}{12} & Ours             & $84.7 \pm 0.6$  & $61.6 \pm 1.4$  & $93.8 \pm 1.2$  \\
                    & Ours w/o terrain & $56.6 \pm 0.8$  & $30.9 \pm 1.2$ & $73.0 \pm 1.3$ \\
\bottomrule
\end{tabular*}
\end{table}

\begin{table*}[t]
  \centering
  \caption{Mean opening-task completion [\%] across articulation-joint damping coefficients $d_h$ in three scenes. }
  \label{tab:compliance}
  \footnotesize
  \setlength{\aboverulesep}{0.42ex}
  \setlength{\belowrulesep}{0.42ex}
  \renewcommand{\arraystretch}{0.96}
  \begin{tabular*}{\textwidth}{@{\extracolsep{\fill}}lccccc@{}}
    \toprule
    \textbf{Method} & \multicolumn{5}{c}{\textbf{$\boldsymbol{d_h}$: N$\cdot$m$\cdot$s/rad (Scenes~1,~3); N$\cdot$s/m (Scene~2)}} \\
    \midrule
    \textbf{Scene 1 (oven door)} & $3.0$ & $6.0$ & $12.0$ & $24.0$ & $48.0$ \\
    \cmidrule(lr){2-6}
    \hspace{0.6em}Ours           & $100.0 \,\pm\, 0.0$ & $91.7 \,\pm\, 0.9$ & $90.4 \,\pm\, 1.2$ & $87.5 \,\pm\, 0.3$ & $82.8 \,\pm\, 0.4$ \\
    \hspace{0.6em}Ours w/o comp. & $95.9 \,\pm\, 0.1$ & $86.5 \,\pm\, 1.0$ & $80.7 \,\pm\, 0.2$ & $79.7 \,\pm\, 0.3$ & $78.5 \,\pm\, 0.1$ \\
    \midrule
    \textbf{Scene 2 (drawer)} & $0.05$ & $0.10$ & $0.20$ & $0.40$ & $0.80$ \\
    \cmidrule(lr){2-6}
    \hspace{0.6em}Ours           & $100.0 \,\pm\, 0.0$ & $95.9 \,\pm\, 0.8$ & $93.6 \,\pm\, 0.3$ & $93.5 \,\pm\, 1.3$ & $92.4 \,\pm\, 0.2$ \\
    \hspace{0.6em}Ours w/o comp. & $96.4 \,\pm\, 0.2$ & $92.2 \,\pm\, 0.2$ & $91.1 \,\pm\, 0.3$ & $90.1 \,\pm\, 0.0$ & $91.2 \,\pm\, 0.0$ \\
    \midrule
    \textbf{Scene 3 (closet door)} & $1.0$ & $2.0$ & $4.0$ & $8.0$ & $16.0$ \\
    \cmidrule(lr){2-6}
    \hspace{0.6em}Ours           & $100.0 \,\pm\, 0.0$ & $99.8 \,\pm\, 0.3$ & $99.4 \,\pm\, 0.3$ & $97.8 \,\pm\, 0.6$ & $98.1 \,\pm\, 0.2$ \\
    \hspace{0.6em}Ours w/o comp. & $99.4 \,\pm\, 0.6$ & $99.2 \,\pm\, 0.2$ & $98.4 \,\pm\, 0.3$ & $98.9 \,\pm\, 0.2$ & $96.8 \,\pm\, 0.2$ \\
    \bottomrule
  \end{tabular*}
\end{table*}

\subsubsection{Compliance under Articulation Damping}
To evaluate the force-sensorless compliance layer, we scale the nominal articulation damping of each object by factors of $1$, $2$, $4$, $8$, and $16$ and compare execution with and without compliance over $N=10$ trials per condition (\cref{tab:compliance}).
The nominal damping coefficients are $3.0$~N$\cdot$m$\cdot$s/rad, $0.05$~N$\cdot$s/m, and $1.0$~N$\cdot$m$\cdot$s/rad for Scenes~1--3, respectively.

\begin{figure}[!ht]
  \centering
  \includegraphics[width=\columnwidth]{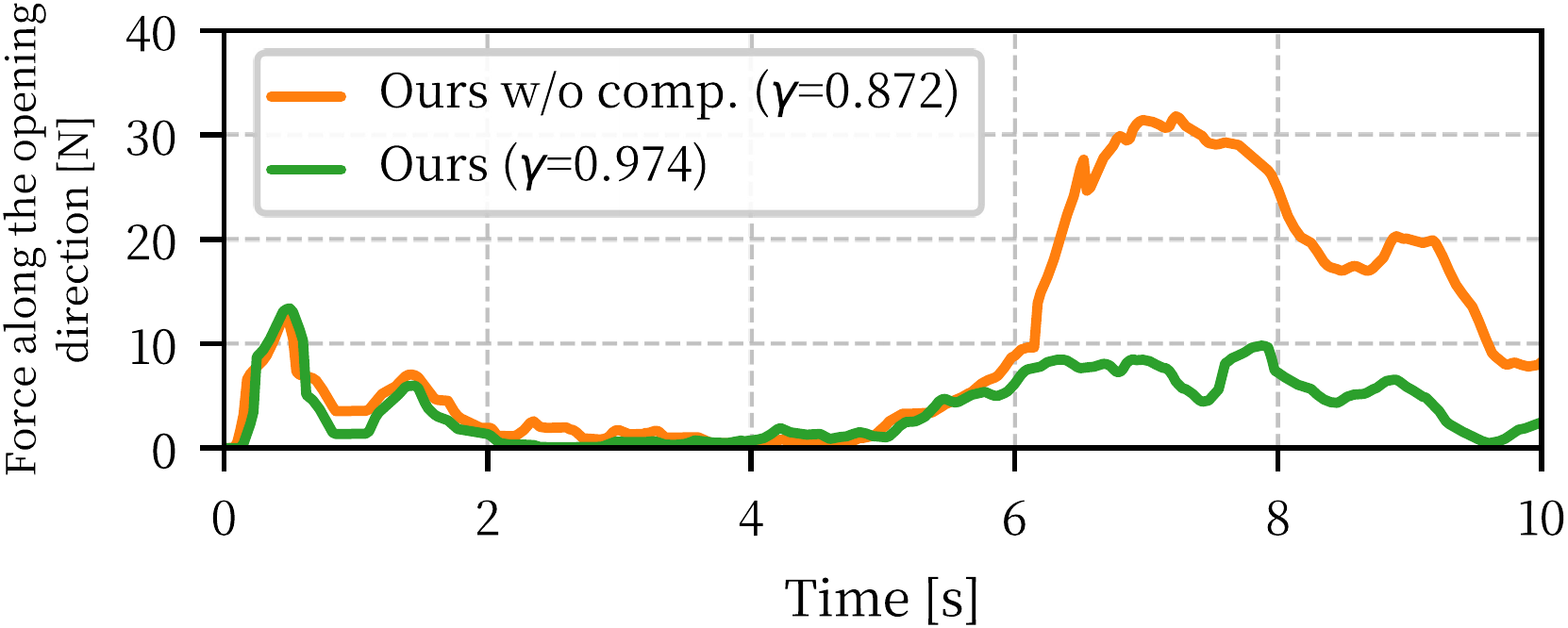}
\caption{Interaction force during Scene~2 opening with and without compliance. Compliance reduces the peak task-direction interaction force while increasing directional alignment $\gamma$ with the motion.}
  \label{fig:force}
\end{figure}

Compliance improves completion across all three scenes, with the largest gains in Scenes~1 and~2.
Averaged over the tested damping range, completion increases from $84.3\%$ to $90.5\%$ in Scene~1 and from $92.2\%$ to $95.1\%$ in Scene~2.
The benefit becomes more pronounced as articulation damping increases: without compliance, completion degrades as larger interaction loads accumulate, whereas bounded admittance maintains higher completion over the same damping range.
Scene~3 remains near saturation for both variants because the task is comparatively less constrained.
These results show that force-sensorless compliance improves robustness to varying articulation resistance without a wrist force sensor.

\subsubsection{Interaction-Force Analysis}

We further examine how compliance changes the interaction force in Scene~2 (\cref{fig:force}).
Let $\gamma$ denote the time-averaged directional alignment between the interaction force and the opening direction,
\begin{equation}
\gamma=\frac{1}{T}\int_{0}^{T}
\frac{\mathbf f(t)\cdot\hat{\mathbf d}}{\lVert\mathbf f(t)\rVert}\,\mathrm{d}t,
\label{eq:gamma}
\end{equation}
where $\mathbf f(t)$ is the interaction force, $\hat{\mathbf d}$ is the unit vector along the opening direction, and $T$ is the duration of the opening motion.
With compliance, the peak opening-direction force decreases from approximately $32$\,N to $10$\,N, while $\gamma$ increases from $0.872$ to $0.974$.
Thus, compliance reduces excessive loading and directs more of the interaction force along the task-relevant motion direction, explaining the improved completion under higher articulation damping.

\subsection{Real-World Deployment}

\begin{figure}[!h]
  \centering
  \includegraphics[width=\columnwidth,trim=37bp 315bp 37bp 18bp,clip]{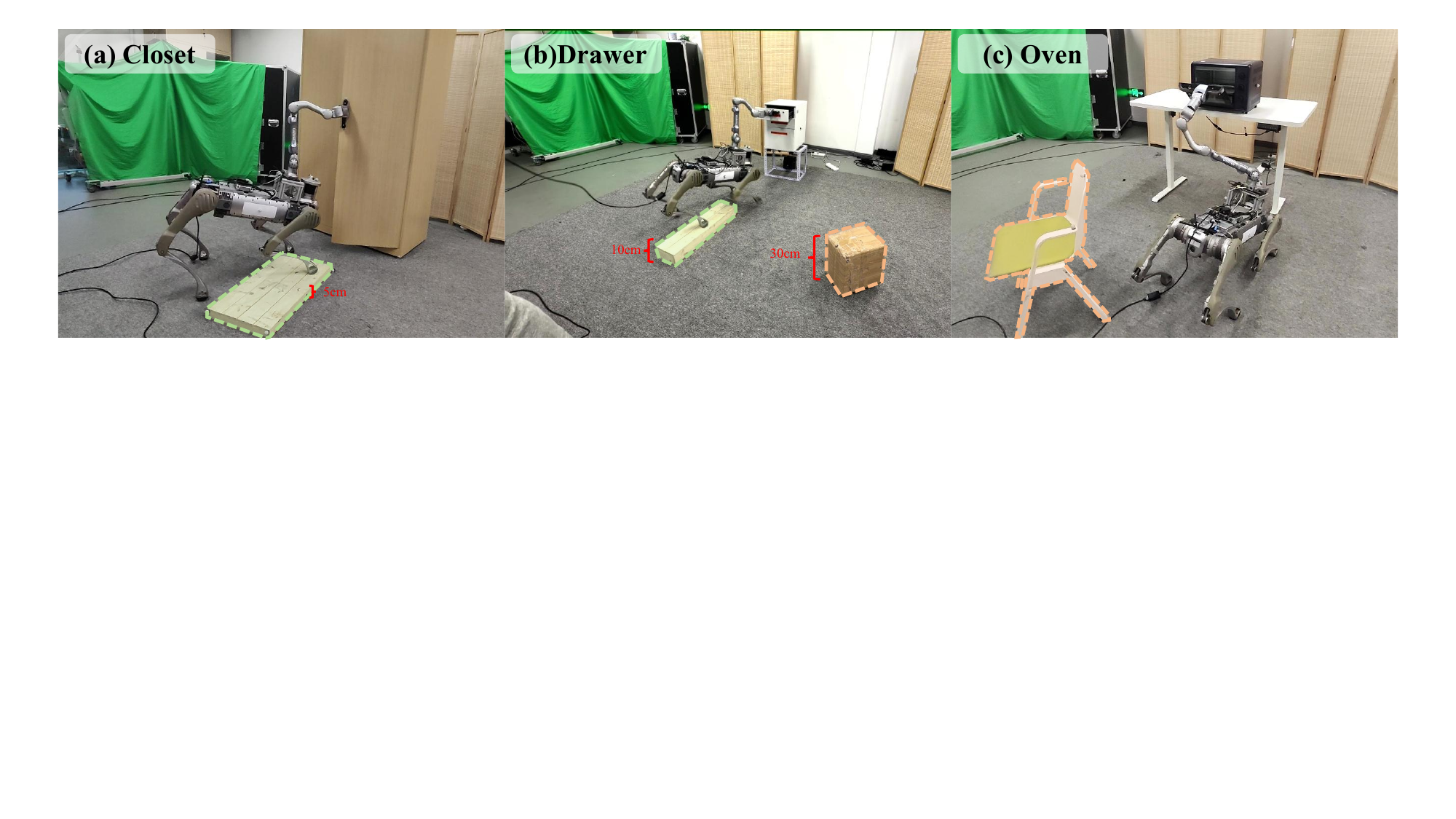}
\caption{Real-world articulated-object manipulation under obstacle-avoidance and terrain-traversal conditions.}
  \label{fig:real_world}
\end{figure}

We deploy the complete framework on the B2Z1 platform. Vicon provides calibrated poses of the robot, articulated objects, obstacles, and handles for scene reconstruction and offline LEAKR planning. During execution, the simulated terrain sampler is replaced by geometric queries over the calibrated scene. Using the measured base pose and joint-based foot kinematics, we construct the same local terrain-height, height-difference, and edge-distance features used during training. Thus, the learned low-level policy transfers to hardware without additional training, while the calibrated external sensing system provides terrain perception.

As shown in \cref{fig:real_world}, we evaluate a vertically hinged closet door, a horizontally hinged oven door, and a prismatic drawer under obstacle-free, obstacle-avoidance, and terrain-traversal conditions.
The terrain cases include a $0.05\,\mathrm{m}$ platform and a $0.10\,\mathrm{m}$ elevation change.
The robot successfully executes the planned manipulation motions for all three articulation types under the demonstrated conditions.

\section{Conclusion}

We presented a hierarchical framework for articulated-object loco-manipulation under coupled task and environmental constraints.
LEAKR generates coordinated arm-base trajectories using a five-\ac{dof} legged-base representation, while a terrain-aware whole-body controller adapts leg motion to local terrain without altering the task-required base reference.
Force-sensorless admittance control further mitigates excessive interaction forces during sustained manipulation.
Simulation and real-world experiments demonstrate coordinated manipulation of revolute and prismatic articulated objects while avoiding obstacles and traversing uneven terrain, including terrain elevation changes of up to $0.10\,\mathrm{m}$ in hardware experiments.
Compliance reduces the peak interaction force by more than threefold and improves its alignment with the task motion direction.
Future work will replace externally calibrated terrain geometry with onboard perception and integrate navigation, online coordinated planning, and manipulation execution into continuous long-horizon loco-manipulation.

\setstretch{1.01}
\bibliographystyle{IEEEtran}
\bibliography{IEEEfull}

\end{document}